\documentclass{article}

\usepackage{arxiv}

\usepackage[utf8]{inputenc} 
\usepackage[T1]{fontenc}    
\usepackage[english]{babel}
\usepackage[hidelinks]{hyperref} 
\usepackage{url}            
\usepackage{booktabs}       
\usepackage{amsmath,amssymb}
\usepackage{amsfonts}       
\usepackage{nicefrac}       
\usepackage{microtype}      
\usepackage{array}
\usepackage{graphicx}
\graphicspath{ {./images/} }

\newcommand{\Ca}{C_a}
\newcommand{\ind}{\mathbf{1}}

\title{Cost-Dependent Decision Thresholds for Blocking Suspicious Transactions with Machine Learning}

\author{
  Milton Alejandro Cuervo Ramírez \\
  Department of Systems Engineering\\
  Faculty of Engineering\\
  Universidad de Antioquia\\
  Medellín, Colombia \\
  \texttt{milton.cuervo@udea.edu.co} \\
  \And
  Oswald David Gutiérrez Cortina \\
  Department of Systems Engineering\\
  Faculty of Engineering\\
  Universidad de Antioquia\\
  Medellín, Colombia \\
  \texttt{oswaldd.gutierrez@udea.edu.co} \\
  \AND
  Diego Alejandro Rendón Suaza \\
  Department of Systems Engineering\\
  Faculty of Engineering\\
  Universidad de Antioquia\\
  Medellín, Colombia \\
  \texttt{diego.rendons@udea.edu.co} \\
  \And
  María Bernarda Salazar Sánchez \\
  Intelligent Information Systems Lab In2Lab\\
  Faculty of Engineering\\
  Universidad de Antioquia\\
  Medellín, Colombia \\
  \texttt{bernarda.salazar@udea.edu.co} \\
}

\begin{document}
\maketitle

\begin{abstract}
The cost of approving a fraudulent transaction depends on its amount, whereas blocking and reviewing it entails an administrative expense that is also incurred for legitimate purchases. This asymmetry motivated a comparison between the fixed 0.5 cutoff, Bayes Minimum Risk (BMR), and a cost-weighted decision tree on the IEEE-CIS Fraud Detection dataset. The experiment used 432 features and selected LightGBM from eight configurations by means of two internal temporal training windows. Its Platt calibrator was fitted on early validation data, and the policies were subsequently evaluated, without refitting, on 84,233 later transactions containing 2,960 frauds. BMR achieved the lowest overall cost in all six hypothetical administrative scenarios. With a review cost of 10 USD, it reduced the total cost by 50.16\% relative to the fixed cutoff and captured 77.79\% of the fraudulent amount, while intervening on 7.91\% of legitimate transactions. This economic improvement is explained by the balance between avoided losses and additional reviews, although the probabilistic quality of Platt calibration did not retain on the test set the improvement observed during validation. The findings support an amount-dependent decision rule under the adopted cost matrix, while their scope remains conditioned by the assumption of ideal intervention, the hypothetical administrative costs, and the historical consultation of aggregated labels from the final period.
\end{abstract}

\section{Introduction}
Fraud prevention requires deciding which transactions are worth intervening on without subjecting every purchase to review. Approving a fraudulent transaction may compromise its entire amount, but blocking a legitimate purchase also consumes resources and affects the customer. Consequently, a policy that makes fewer errors does not necessarily incur a lower cost, particularly when transactions sharing the same label involve very different amounts.

The distinction between estimating the class and choosing an action is grounded in Elkan's cost-sensitive decision theory \cite{elkan}: when probabilities are correct and errors are symmetric, the 0.5 cutoff minimizes the expected classification error, whereas an asymmetric cost matrix leads to a different action rule. In credit card fraud, Bahnsen et al. incorporated the transaction amount through BMR \cite{bmr} and later examined the quality of the probabilities used to compute the associated risks \cite{calibrated}. Their example-dependent trees modify both splitting and pruning \cite{csdt}, in contrast to an approach that merely weights errors during conventional fitting.

Almhaithawi et al. combined classification, resampling, and BMR \cite{almhaithawi}, thereby placing monetary savings as a comparison criterion that is closer to the operational problem than overall accuracy. However, the economic use of probabilities also requires verifying how they behave in the future; for this reason, the chronological evaluation builds on the framework proposed by Dal Pozzolo et al. for evolving populations and delayed label availability \cite{dalpozzolo}.

The general objective of this project was to determine the extent to which an amount-dependent rule improves savings relative to a conventional decision on IEEE-CIS. The specific objectives were to formalize the cost matrix and its intervention condition; to establish a predictive and probabilistic baseline with temporal validation and calibration; to compare the fixed cutoff, BMR, and a cost-sensitive tree under common conditions; and to analyze the sensitivity of savings to variations in the administrative cost, including possible changes in the best-performing strategy. The question that ties these objectives together is whether individual economic risk yields a more convenient decision than acting solely on the label assigned by the classifier.

This work presents an experimental comparison on public data, with a clear separation between data preparation, predictor selection, and policy evaluation. The classification cutoff is kept at 0.5 so that the economic effect is studied at the decision stage; the comparison does not aim to introduce a new algorithm or to estimate the operating costs of any particular institution.

\section{Methodology}
\subsection{Data and feature preparation}
IEEE-CIS Fraud Detection contains transactions provided by Vesta and released on Kaggle \cite{dataset}. The labeled transaction file comprises 590,540 rows and 394 columns, while the identity table contributes 144,233 rows and 41 columns, including the shared key. A one-to-one left join on TransactionID preserves every transaction and yields 434 columns. Identity coverage is 24.42\%, so an inner join would restrict the analysis to a population different from the one the system must actually handle.

The 20,663 frauds account for 3.499\% of all transactions, and the top 1\% of frauds by amount concentrates 10.63\% of the total fraudulent amount. This contrast between frequency and economic exposure justifies evaluating both detection and residual loss. In addition, 414 columns contain missing values and 12 exceed 90\% missingness, with gaps arising both from the source tables and from the partial identity coverage. The anonymized C, D, V, and id families are described according to the available information, without attributing to each variable a meaning that has not been published.

The TransactionAmt field is expressed in US dollars (USD), as clarified by the competition organizers regarding its currency conversion \cite{currency}. The original amounts are retained for cost evaluation; however, this documented unit neither turns the amount of a purchase into a net banking loss automatically nor allows the actual review cost to be inferred.

The predictive representation excludes the identifier, the raw timestamp, and the label, and it adds to the 431 permitted original attributes a has\_identity indicator derived from the join correspondence. The resulting 432 inputs comprise 37 categorical and 395 numerical features. The categorical features include product, card and address codes, e-mail domains, M1--M9, device, and fifteen text-valued id columns; their ordinal vocabularies are learned exclusively from the fitting period. Missing values are encoded with an explicit token and unseen levels are assigned $-1$, so the resulting codes do not represent distance, magnitude, or fraud rate.

Numerical features are imputed with medians learned from the same past period, after converting infinite values into missing ones; a column that is entirely empty is retained with zeros and a warning. The preprocessor outputs a dense float32 matrix, while the economic amount is kept separately in float64. No resampling, class weighting, automatic feature selection, or historical aggregates are applied. All classifiers receive the same inputs, although logistic regression incorporates scaling without centering and CatBoost is evaluated on numerical codes rather than native categorical features. Twelve discrepancies involving id codes treated as numerical remain documented: 13, 14, 17--22, 24--26, and 32.

\subsection{Temporal partition and internal selection}
TransactionDT expresses relative seconds without a public calendar origin and spans approximately 182 days. The boundaries at 60\% and 80\% of the time span, each followed by a seven-day gap, define the blocks in Table~\ref{tab:split}; consequently, time fractions do not correspond to row percentages. The gaps exclude 41,399 transactions from both fitting and evaluation, and the validation block is split into chronological halves while keeping simultaneous timestamps together: the early half is used to fit Platt scaling, whereas the late half serves to diagnose probabilities and policies. The supervised test set is drawn from the labeled data, since the Kaggle test set does not publish its labels.

\begin{table}[t]
\caption{Distribution of the temporal blocks}
\label{tab:split}\centering\small
\begin{tabular}{lrr}\toprule
Block & Transactions & Frauds\\\midrule
Training & 380\,815 & 13\,011\\
Gap 1: seven days & 20\,995 & 1\,015\\
Early validation & 42\,046 & 1\,558\\
Late validation & 42\,047 & 1\,517\\
Gap 2: seven days & 20\,404 & 602\\
Final test & 84\,233 & 2\,960\\\bottomrule
\end{tabular}
\end{table}

Model selection compares XGBoost \cite{xgb}, LightGBM \cite{lgb}, CatBoost \cite{cat}, and logistic regression, each with two coupled configurations per algorithm. In the first internal window, models are trained up to 50\% of the training time span and evaluated, after a gap, up to 75\%; in the second, they are trained up to 75\% and evaluated, after a gap, until the end of the training block. Each past period fits its own vocabularies, medians, and scaler, and the corresponding future periods contain 62,815 and 68,759 transactions. The second past period includes the first evaluated future, as expected in an expanding window, which means that the two evaluations cannot be regarded as independent replicates.

Table~\ref{tab:config} presents the configurations that were actually run. The search comprises eight candidates and sixteen fits, rather than every Cartesian combination of their parameters. Selection relies on the mean Average Precision (AP), with equal weight per window and exact lexicographic tie-breaking; neither calibration, early stopping, nor downstream costs enter this ranking. This selection was preceded by an exploratory comparison of the four baselines on late validation, a circumstance that is taken into account when interpreting the design.

\begin{table*}[t]
\caption{Evaluated configurations and fitting parameters}
\label{tab:config}\centering\footnotesize
\renewcommand{\arraystretch}{1.12}
\begin{tabular}{>{\raggedright\arraybackslash}p{.11\textwidth}>{\raggedright\arraybackslash}p{.35\textwidth}>{\raggedright\arraybackslash}p{.22\textwidth}>{\raggedright\arraybackslash}p{.22\textwidth}}\toprule
Model & Fixed parameters & Reference & Regularized\\\midrule
Boosting: common & 250 iterations; learning rate 0.05; seed 42; four threads & \multicolumn{2}{p{.45\textwidth}}{Two configurations per algorithm with the same number of iterations and learning rate.}\\
XGBoost & \texttt{subsample}=0.8; \texttt{colsample\_bytree}=0.8; hist method; \texttt{binary:logistic} objective; \texttt{eval\_metric}=aucpr & Depth 6; \texttt{min\_child\_weight}=10; default L2 & Depth 4; \texttt{min\_child\_weight}=20; \texttt{reg\_lambda}=10\\
LightGBM & \texttt{subsample}=0.8; \texttt{colsample\_bytree}=0.8; \texttt{subsample\_freq}=0 (default) & 63 leaves; minimum of 50 samples per leaf; default L2 & 31 leaves; minimum of 100 samples per leaf; \texttt{reg\_lambda}=5\\
CatBoost & \texttt{eval\_metric}=AUC; automatic file writing disabled; numerical ordinal input & Depth 6; default leaf L2 & Depth 4; \texttt{l2\_leaf\_reg}=10\\
Logistic & \texttt{solver}=saga; maximum of 500 iterations; seed 42; \texttt{StandardScaler(with\_mean=False)} & $C=0.1$ & $C=0.01$\\\midrule
Platt & Logit with $10^{-6}$ clipping; \texttt{solver}=lbfgs; $C=10^6$; maximum of 1,000 iterations & \multicolumn{2}{p{.45\textwidth}}{One dedicated calibrator per predictor, fitted on early validation.}\\
Action tree & Depth 12; minimum of 250 samples per leaf; seed 42; Gini impurity; cost-difference weights & \multicolumn{2}{p{.45\textwidth}}{One tree for each $\Ca\in\{1,5,10,20,50,100\}$ USD.}\\\bottomrule
\end{tabular}
\par\vspace{2pt}\begin{minipage}{.96\textwidth}\footnotesize
Default values correspond to the recorded versions: XGBoost 3.2.0, LightGBM 4.7.0, CatBoost 1.2.10, and scikit-learn 1.9.1. The alternatives modify parameters jointly and are therefore not single-parameter ablations. In LightGBM, \texttt{subsample\_freq}=0 keeps row subsampling disabled. The metrics configured within each library do not replace the common AP used for selection.
\end{minipage}
\end{table*}

\subsection{Cost matrix and intervention condition}
The observed label is denoted by $y_i\in\{0,1\}$, the original amount by $A_i\geq0$, and the administrative cost by $\Ca>0$, both expressed in USD. The matrix in Table~\ref{tab:matrix} assumes that blocking and reviewing a transaction prevents the entire fraudulent loss, at the same expense for both classes, and that approving a legitimate transaction incurs no cost within this model.

\begin{table}[t]
\caption{Per-transaction cost matrix in USD}
\label{tab:matrix}\centering
\begin{tabular}{lcc}\toprule
Observed state & Approve & Intervene\\\midrule
Fraud & $A_i$ & $\Ca$\\
Legitimate & $0$ & $\Ca$\\\bottomrule
\end{tabular}
\end{table}

For an estimated probability $p_i$, the expected risks compared by BMR are
\begin{equation}
R_i(\text{approve})=p_iA_i,\qquad R_i(\text{intervene})=\Ca.
\end{equation}
Intervention is triggered if $p_iA_i>\Ca$, which is equivalent to $p_i>p_i^*=\Ca/A_i$ when $A_i>0$. Approving in the event of a tie and whenever $A_i=0$ avoids decisions that offer no strict gain; when $A_i\leq\Ca$, no valid probability justifies intervention under this matrix. The boundary is therefore economic and transaction-dependent, while the classification cutoff remains at 0.5.

The realized cost of a policy $d_i\in\{0,1\}$ is
\begin{equation}
C(d;\Ca)=\Ca\sum_i d_i+\sum_i y_iA_i(1-d_i).
\end{equation}
The savings relative to the trivial baseline, $S_{\rm ref}$, and the improvement over the fixed cutoff, $M_{\rm fixed}$, are computed as
\begin{equation}
S_{\rm ref}=1-\frac{C(d;\Ca)}{C_{\rm ref}},\qquad M_{\rm fixed}=1-\frac{C(d;\Ca)}{C_{\rm fixed}},
\end{equation}
with $C_{\rm ref}=\min(\sum_i y_iA_i,N\Ca)$. These denominators distinguish the usefulness of a policy relative to a learned policy from its usefulness relative to the best trivial action, and they admit negative values whenever a policy turns out to be more expensive than its reference.

\subsection{Calibration and compared policies}
Prior to internal selection, each baseline classifier was trained on the full training block and received its own Platt calibrator, learned from the 42,046 early validation transactions. The sigmoid transformation on logits \cite{niculescu} uses the clipped raw probabilities, without directly accessing the 432 inputs:
\begin{equation}
\begin{aligned}
\widetilde p_i&=\min(1-\epsilon,\max(\epsilon,p_i^{\rm raw})),\\
p_i^{\rm cal}&=\sigma\left(a\log\frac{\widetilde p_i}{1-\widetilde p_i}+b\right),\quad\epsilon=10^{-6}.
\end{aligned}
\end{equation}
The selection of LightGBM coincided with a baseline that had already been trained, which made it possible to verify and reuse that fit and its calibrator without transferring parameters from another model or repeating identical training runs. The main economic analysis proceeded with this predictor; the choice among the four algorithms was not based on realized cost.

The fixed policy intervenes if $p_i^{\rm cal}\geq0.5$, and BMR applies the risk condition stated above. As a third policy, one tree per scenario learns the target $t_i=\ind[y_iA_i>\Ca]$ with weight $w_i=|y_iA_i-\Ca|$, normalized by its mean. The empirical cost decomposes into a constant plus the weighted error with respect to $t_i$, although greedy impurity-based fitting does not guarantee the global minimum. The tree takes features as input and returns actions; its weights represent economic differences rather than class balancing, and it does not use LightGBM probabilities.

The administrative scenarios are $\Ca\in\{1,5,10,20,50,100\}$ USD. The smaller values draw on prior studies that examine costs in euros for other payment processors \cite{bmr,calibrated}, which are taken as numerical guidance rather than as a conversion or an estimate for IEEE-CIS. All six values remained hypothetical and were fixed before the test stage; 10 USD is used as an illustrative reading example and was not selected on the basis of the observed savings.

\subsection{Metrics and diagnostics}
The common AP is computed as the sum of precision weighted by increments in recall, which differs from integrating the precision--recall curve with the trapezoidal rule. Brier score and log-loss assess probabilistic quality, whereas recall, precision, and the false intervention rate $\mathrm{FPR}=FP/(FP+TN)$ describe the actions taken at the specified cutoff. Amount-weighted recall, $\sum_{i:y_i=1}A_id_i/\sum_{i:y_i=1}A_i$, makes it possible to determine whether detection is concentrated on higher-value losses, without confusing it with savings net of review costs.

Late validation included three sub-periods and six amount bands, together with the concentration of approved fraud and the sensitivity of the probabilities. The model, calibrator, policies, scenarios, and metrics were then fixed before the test stage. The final subgroups do not adjust any decision; the boxplot describes the stored individual probabilities by means of quartiles and whiskers extending to 1.5 interquartile ranges, along with the mean and the observed frequency for each band. It neither represents confidence intervals nor generates new predictions.

The repository \cite{repo} provides traceability by linking sources, the manifest, and results. Before the test stage, equivalence across computing environments was verified on twelve tables with a tolerance of $10^{-8}$, and subsequent retrieval queries verified evidence without repeating inference.

\section{Results and discussion}
\subsection{Model comparison and probabilistic reliability}
Table~\ref{tab:models} gathers the six metrics for the eight candidates across the internal windows. The LightGBM reference configuration achieved the highest mean AP, whereas the CatBoost reference configuration produced slightly more precise alerts and a lower FPR at the 0.5 cutoff, together with lower recall. This combination explains why the notion of a ``best classifier'' depends on the criterion: selecting by precision would favor more concentrated alerts, whereas AP prioritizes ranking across thresholds. The choice of LightGBM is consistent with the declared rule, but it does not demonstrate that this model minimizes cost among the four algorithms.

\begin{table*}[t]
\caption{Predictive metrics of the models in internal temporal validation}
\label{tab:models}\centering\small
\begin{tabular}{lrrrrrr}\toprule
Configuration & AP & Brier & Log-loss & Recall (\%) & Precision (\%) & FPR (\%)\\\midrule
LightGBM reference & 0.58812 & 0.02329 & 0.09593 & 34.32 & 87.25 & 0.20 \\
LightGBM regularized & 0.56857 & 0.02369 & 0.09772 & 33.63 & 87.48 & 0.19 \\
XGBoost reference & 0.55486 & 0.02403 & 0.09953 & 32.28 & 87.42 & 0.19 \\
XGBoost regularized & 0.52203 & 0.02514 & 0.10415 & 28.48 & 87.06 & 0.17 \\
CatBoost reference & 0.51511 & 0.02526 & 0.10597 & 29.07 & 88.59 & 0.15 \\
CatBoost regularized & 0.49123 & 0.02609 & 0.10920 & 26.85 & 87.40 & 0.16 \\
Logistic reference & 0.37069 & 0.02973 & 0.12467 & 16.44 & 82.62 & 0.14 \\
Logistic regularized & 0.37068 & 0.02973 & 0.12467 & 16.44 & 82.62 & 0.14 \\
\bottomrule\end{tabular}
\par\vspace{2pt}\begin{minipage}{.95\textwidth}\footnotesize
Metrics computed on uncalibrated (raw) probabilities and averaged with equal weight per window. Recall, precision, and FPR use the 0.5 cutoff and are not rates derived from a pooled confusion matrix. AP is the sole selection criterion. Lower Brier score and log-loss are favorable, and FPR should be interpreted together with recall and review cost.
\end{minipage}
\end{table*}

The regularized alternatives did not improve AP relative to their reference configurations, and the two logistic variants were practically tied, so the search conducted provided no evidence in favor of these joint modifications. The gap between logistic regression and boosting is conditioned by the ordinal inputs, since a linear effect on arbitrary codes is more restrictive than separating their ranges through trees. The comparison therefore does not allow the gap to be attributed solely to the algorithm, nor does it rule out an alternative representation for logistic regression or the use of native categorical features in CatBoost.

Table~\ref{tab:prob} shows that the improvement in Brier score and log-loss obtained with Platt scaling on late validation did not carry over to the test set. In contrast, AP remained unchanged between raw and Platt probabilities within each population, because the transformation preserved the risk ranking in this run. This contrast indicates that ranking transactions and assigning them adequate probabilities are distinct properties: the mean Platt probability shifted from lying below the validation prevalence (3.61\%) to lying above the test prevalence (3.51\%). The previously fixed calibrator was retained, thereby avoiding its selection on the final population.

\begin{table}[t]
\caption{Probabilistic quality of LightGBM in validation and test}
\label{tab:prob}\centering\small
\begin{tabular}{llrrr}\toprule
Population & Probability & AP & Brier & Log-loss\\\midrule
Late & Raw & 0.50440 & 0.02435 & 0.09750\\
validation & Platt & 0.50440 & 0.02406 & 0.09645\\
Final & Raw & 0.51780 & 0.02279 & 0.09471\\
test & Platt & 0.51780 & 0.02300 & 0.09515\\\bottomrule
\end{tabular}
\end{table}

\subsection{Cost and intervention trade-off}
Table~\ref{tab:costs} reveals an overall advantage of BMR across all six administrative costs. This advantage should not be read as a uniform reduction or as proof of optimality for any cost: as $\Ca$ increases, intervention requires a higher expected risk, which changes which transactions offset the review expense. The trivial baseline also changes, from intervening on everything at 1 and 5 USD to approving everything from 10 USD onward within the evaluated grid.

\begin{table}[t]
\caption{Total cost of the policies per administrative scenario in USD}
\label{tab:costs}\centering\small
\begin{tabular}{rrrr}\toprule
$\Ca$ (USD) & Fixed 0.5 & BMR & Tree\\\midrule
1 & 350\,614.63 & \textbf{50\,285.76} & 86\,169.78 \\
5 & 356\,326.63 & \textbf{126\,957.37} & 167\,704.70 \\
10 & 363\,466.63 & \textbf{181\,140.26} & 228\,707.97 \\
20 & 377\,746.63 & \textbf{226\,249.60} & 276\,727.44 \\
50 & 420\,586.63 & \textbf{309\,995.57} & 357\,072.31 \\
100 & 491\,986.63 & \textbf{374\,372.19} & 400\,085.92 \\
\bottomrule\end{tabular}
\end{table}

With $\Ca=10$ USD, BMR reduced the cost by 50.16\% relative to the fixed cutoff and by 59.91\% relative to approving everything, which is the best trivial baseline in this scenario. The explanation emerges when the cost components are separated: compared with the fixed cutoff, BMR added 66,530 USD in intervention expenses and reduced the amount of approved fraud by 248,856.371 USD, resulting in a net reduction of 182,326.371 USD. The benefit therefore stemmed from avoiding enough economic exposure to offset the additional reviews, rather than from eliminating false positives.

\begin{figure}[t]
\centering\includegraphics[width=0.75\textwidth]{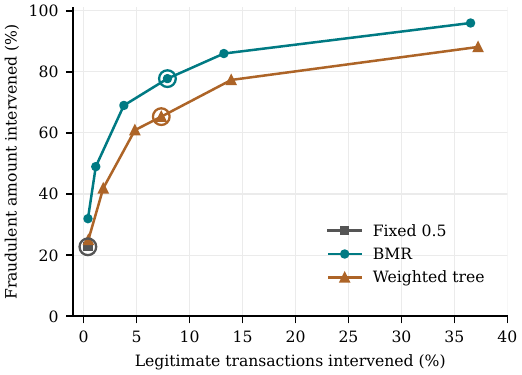}
\caption{Trade-off between intervention on legitimate transactions and monetary capture. Each point corresponds to one scenario, and open circles indicate $\Ca=10$ USD. The fixed policy occupies a single point because its actions do not depend on $\Ca$. Lines merely connect the six evaluated scenarios.}
\label{fig:tradeoff}
\end{figure}

Table~\ref{tab:operation} helps interpret this trade-off. BMR showed lower precision because a larger fraction of its interventions corresponded to legitimate transactions, yet its monetary capture increased far more than its count-based recall. Figure~\ref{fig:tradeoff}, entitled ``Trade-off between intervention on legitimate transactions and monetary capture'', shows that the policies move along distinct operating combinations, so an institution with limited review capacity could not adopt these results without incorporating that constraint.

\begin{table}[t]
\caption{Operational indicators of the policies with an administrative cost of 10 USD}
\label{tab:operation}\centering\small
\begin{tabular}{lrrrr}\toprule
Policy & Alerts & Recall & FPR & Amount recall\\\midrule
Fixed 0.5 & 1\,428 & 37.26\% & 0.40\% & 22.71\%\\
BMR & 8\,081 & 55.84\% & 7.91\% & 77.79\%\\
Tree & 7\,212 & 42.43\% & 7.33\% & 65.34\%\\\bottomrule
\end{tabular}
\end{table}

Comparison with trivial baselines prevents a misleading conclusion when a policy improves on the fixed cutoff but remains unnecessarily costly. With $\Ca=1$ USD, the tree exceeds the cost of intervening on all transactions, and with $\Ca=100$ USD, the fixed cutoff exceeds the cost of approving everything. Keeping the same cutoff preserves the actions across scenarios, even though the economic convenience of those actions changes with the price of review.

\subsection{Temporal sensitivity and heterogeneity by amount}
The aggregate advantage did not hold for every development sub-period: BMR achieved the lowest cost in 17 of the 18 period/$\Ca$ combinations in validation, with one exception favoring the tree in the third period at 100 USD. On the test set it prevailed in all 18 combinations, but its FPR at 10 USD rose from 5.78\% in validation to 7.91\%, while its improvement over the fixed cutoff declined from 57.51\% to 50.16\%. This suggests that preserving a relative advantage is not equivalent to preserving the review workload, a distinction that is relevant when transferring the policy to future periods.

\begin{figure}[t]
\centering\includegraphics[width=0.75\textwidth]{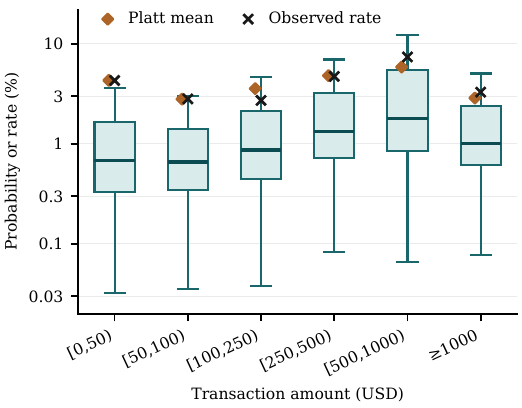}
\caption{Distribution of Platt probabilities by amount. Boxes span the first to third quartiles, with a median line and whiskers extending to the most extreme observations within 1.5 interquartile ranges; outlying points are omitted. Diamonds indicate the mean and crosses the observed frequency. The vertical axis is logarithmic and amount bands are expressed in USD.}
\label{fig:bands}
\end{figure}

Figure~\ref{fig:bands}, ``Distribution of Platt probabilities by amount'', shows that transactions within the same monetary range receive heterogeneous risks. In the [500,1000) USD band, the median probability is 1.79\% and the mean is 5.84\%, which reveals a tail of high risks within the band; replacing these probabilities with a single average would discard information that matters for the individual decision. The observed frequency of 7.38\% exceeds the estimated mean and reproduces the underestimation detected during validation, although the boxplot alone does not constitute a calibration test, since the box summarizes individual probabilities rather than the uncertainty of that frequency.

The monetary mismatch in the [500,1000) band amounts to 93,714.35 USD of expected fraud against 128,656.95 USD of observed fraud, whereas the [100,250) band exhibits overestimation. Overall exposure falls only 2.07\% below the observed value because differences of opposite sign offset each other. This global closeness does not guarantee adequate decisions within each band, and it explains why amount-based diagnostics add information that neither AP nor the mean probability provides.

The sensitivity analysis did not identify a change in the overall winner across the six administrative costs. The temporal exception observed in validation prevents this stability from being extended to every subpopulation, and the discrete grid does not allow continuous ranges of optimality to be established. The evidence thus addresses the planned scenario analysis without forcing the existence of a transition that the data did not reveal.

\section{Conclusions}
Formalizing costs made it possible to establish that the transaction amount changes the most convenient action even when the classifier assigns the same label. The condition $p_iA_i>\Ca$ provides an operational interpretation of the first objective: intervening depends on how much economic risk is avoided, and not merely on whether a transaction exceeds a fraud threshold. When the amount does not exceed the administrative cost, the matrix itself rules out any intervention with a strictly positive expected gain.

The temporal baseline showed that discrimination and probabilistic reliability must be examined separately. LightGBM was the configuration selected under the declared criterion, but Platt scaling did not retain on the test set the probabilistic improvement observed in validation. This finding limits the use of calibration as a permanent guarantee and reinforces the need to examine amount groups, where a close global average may conceal economically significant errors.

The comparison of policies answered the economic objective favorably: incorporating risk and amount through BMR proved more convenient than acting on the label in the scenarios studied. The observed mechanism was the offsetting of additional reviews by a lower exposure to approved fraud, so that a drop in precision did not by itself imply a worse decision. The usefulness demonstrated in this sample corresponds to the assumed matrix and does not replace an assessment of review capacity or of the effects on customers.

The sensitivity analysis did not reveal a transition in the overall winner within the six costs examined, although it did reveal temporal variation in the benefit and a development exception favoring the tree. The fourth objective is thus answered in terms of discrete scenarios: the persistence of BMR as the best overall alternative is a finding, whereas continuous ranges in which the preferred strategy changes remain unidentified. Further work requires observed administrative costs and an additional, independent temporal evaluation.

\section{Limitations}
The matrix assumes fully effective intervention and excludes review capacity, recoveries, and additional commercial harm; although the amounts are expressed in USD, the administrative costs were not estimated for a real institution. Selection by AP, the ordinal representation, the twelve id columns treated as numerical, and the absence of native categorical features in CatBoost also condition the scope of the comparison, and no ablation was performed to disentangle these effects.

The evaluation preserves chronological order, but the exploratory data analysis and the historical selection of gaps consulted aggregated labels from the final period; therefore, the test set does not constitute a fully blind hold-out by design. Late validation was used for development, and the two internal future periods are not independent replicates. The subgroups and the boxplot are descriptive diagnostics, without confidence intervals or tests of statistical superiority. The final policies remained fixed after the test set was consulted, and any subsequent selection will require a new experiment and a new population.

\noindent\begin{minipage}{\columnwidth}
\section*{Acknowledgments}
The authors thank Professor María Bernarda Salazar Sánchez for her guidance and methodological review during the Integrative Project II course of the Systems Engineering program at Universidad de Antioquia.
\end{minipage}

\end{document}